\documentclass[letterpaper]{article}
\usepackage{aaai2027}
\usepackage[hyphens]{url}
\usepackage{graphicx}
\usepackage{natbib}
\usepackage{caption}
\usepackage{amsmath,amsfonts,amssymb}
\usepackage{booktabs}
\title{Unpaired Video-to-Point-Cloud Action Recognition via Topology-Guided Relational Alignment}

\author{
    Zhongcheng Hong\textsuperscript{\rm 1},
    Tong Wu\textsuperscript{\rm 1},
    Yanbin Liu\textsuperscript{\rm 2},
    Tongyan Hua\textsuperscript{\rm 3},
    Wufan Zhao\textsuperscript{\rm 3},
    Sira Yongchareon\textsuperscript{\rm 1}
}
\affiliations{
    \textsuperscript{\rm 1}Department of Data Science and Artificial Intelligence, School of Engineering, Computer and Mathematical Sciences, Auckland University of Technology, Auckland, New Zealand\\
    \textsuperscript{\rm 2}Australian Artificial Intelligence Institute, University of Technology Sydney, Sydney, Australia\\
    \textsuperscript{\rm 3}The Hong Kong University of Science and Technology (Guangzhou), Guangzhou, China\\
    zhongcheng.hong@autuni.ac.nz, tong.wu@autuni.ac.nz, yanbin.liu@uts.edu.au, t.hua.msc@outlook.com, wufanzhao@hkust-gz.edu.cn, sira.yongchareon@aut.ac.nz
}

\newcommand{\method}{Topo-RA}
\newcommand{\cmark}{\checkmark}

\newcommand{\cls}{\mathcal{Y}}
\newcommand{\R}{\mathbb{R}}

\begin{document}

\maketitle

\begin{abstract}
RGB videos provide useful auxiliary semantics for point-cloud action recognition, yet most cross-modal transfer methods require synchronized RGB--point-cloud pairs. We formulate \emph{unpaired video-point-cloud action recognition}, where RGB videos are available only as label-shared auxiliary data during training and inference remains point-cloud-only. Shared labels identify corresponding action classes, but do not specify the relations among them across the video and point-cloud feature spaces. We propose \method{}, a topology-guided relational alignment framework that transfers video semantics by aligning action-class relations instead of individual samples. \method{} constructs a stable video class topology from shared video prototypes and matches it with a differentiable batch-induced point-cloud topology using Pearson correlation between their vectors of pairwise class similarities. To make this topology action-discriminative, an asymmetric shared-private video decomposition separates the projected representation into a discriminative shared component and a classifier-uninformative complementary residual. Experiments on three multimodal action datasets show consistent improvements over point-cloud-only and unpaired-transfer methods, while approaching representative paired-transfer methods.
\end{abstract}

\begin{links}
    \link{Code}{https://github.com/agenthong/Topo-RA}
\end{links}

\begin{figure}[t]
    \centering
    \includegraphics[width=\linewidth]{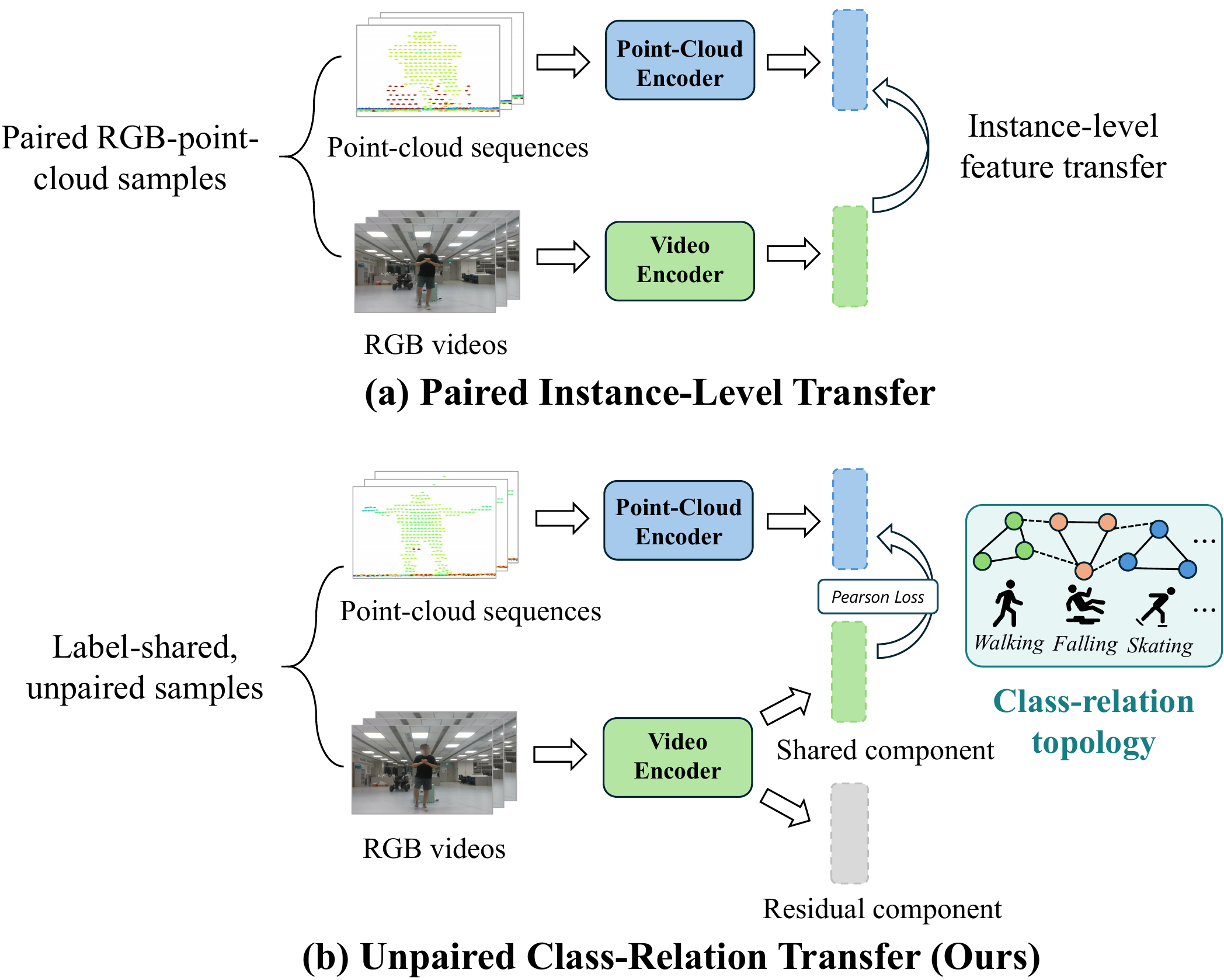}
    \caption{\textbf{Paired instance-level transfer vs.\ unpaired class-relation transfer.} (a) Paired cross-modal methods rely on sample correspondence to transfer individual RGB and point-cloud representations. (b) \method{} requires only a shared action-label space: the action-discriminative video component defines a class-relation topology for point-cloud transfer, while a complementary residual retains the excluded video information and RGB--point-cloud instances remain unpaired.}
    \label{fig:framework}
\end{figure}

\section{Introduction}

RGB videos can provide useful training-time semantics for point-cloud action recognition while inference remains point-cloud-only. A conventional route to RGB supervision would rely on paired multimodal transfer objectives. When synchronized observations are available, instance-level contrastive learning, feature regression, distillation, and missing-modality reconstruction can provide direct cross-modal signals~\cite{mmact,reli11d,crossmodal_skeleton,scople,neuron,comodo,actionmae}. However, RGB-to-point-cloud action recognition with point-cloud-only inference does not inherently require such sample identities. If the final goal is a stronger point-cloud classifier rather than a joint multimodal system, RGB videos and point clouds only need to share action semantics. This calls for a correspondence-free transfer formulation in which auxiliary RGB data improves the target point-cloud recognizer without exposing paired samples.

The feasibility of such a formulation rests on the observation that label-shared auxiliary data can still shape a unimodal decision space. A video set and a point-cloud set may contain different subjects, viewpoints, and executions, yet both organize samples around the same action categories. Recent unpaired multimodal learning, exemplified by UML~\cite{better_together}, provides evidence for this broader principle: auxiliary modalities can strengthen unimodal models even without paired samples. Its shared label space establishes corresponding class anchors across modalities, but label supervision treats these anchors individually and leaves their inter-class geometry unspecified. This distinction is critical for video-to-point-cloud action recognition, where sparse point-cloud sequences differ from RGB videos in spatial density, temporal phase, motion amplitude, and sensor noise. Across this modality gap, label-level sharing alone does not determine which additional action structure should be transferred.

We formalize this problem as \emph{unpaired video-point-cloud action recognition}: the two modalities share the same action label space, video-point-cloud pairs are not used for training, and testing is point-cloud-only. As illustrated in Figure~\ref{fig:framework}(a), paired transfer derives cross-modal supervision from instance-level RGB--point-cloud correspondence. In contrast, Figure~\ref{fig:framework}(b) shows that \method{} retains only label correspondence and transfers the class-relation topology extracted from the action-discriminative video component, without matching individual cross-modal samples. This setting removes the most direct cross-modal supervision and makes two simple designs unreliable. A shared classifier connects modalities only through per-class prediction targets and does not constrain how different classes are organized, while treating arbitrary same-class video and point-cloud samples as positives may inject noise because the corresponding action instances can differ substantially. The desired supervision should be richer than isolated label anchors but more stable than instance matching.

Our central hypothesis is that action-class relations provide a correspondence-free transfer signal. Shared labels identify corresponding class anchors, and the relations among these anchors capture complementary structure that should be partially shared across modalities despite unpaired samples. We therefore propose \method{}, a topology-guided relational alignment framework that augments label-level unpaired transfer with class-relation supervision. \method{} maintains a class-wise video prototype memory to construct a stable teacher topology and forms a differentiable point-cloud student subgraph from the classes present in each mini-batch. A Pearson objective matches the global pattern of pairwise class similarities across the two subgraphs without requiring their absolute similarity values or individual video-point-cloud samples to coincide. To construct the teacher from action-discriminative evidence, we further introduce an asymmetric shared-private video decomposition: the shared component is optimized for action prediction, while the complementary residual is discouraged from carrying class-discriminative information through the shared classifier, and a reconstruction constraint keeps the two components a complete split of the projected feature.

Our contributions are summarized as follows:
(1) We formulate unpaired video-point-cloud action recognition, a label-shared but correspondence-free setting where RGB videos are used only as training-time auxiliary data and inference remains point-cloud-only.
(2) We propose \method{}, which augments label-level unpaired transfer with class-relation supervision by matching a stable video teacher topology to differentiable point-cloud batch subgraphs.
(3) We introduce an asymmetric shared-private video decomposition that constructs the teacher from an action-discriminative component while preserving complementary information through a reconstruction residual that is uninformative to the shared classifier.

\begin{figure*}[t]
    \centering
    \includegraphics[width=\linewidth]{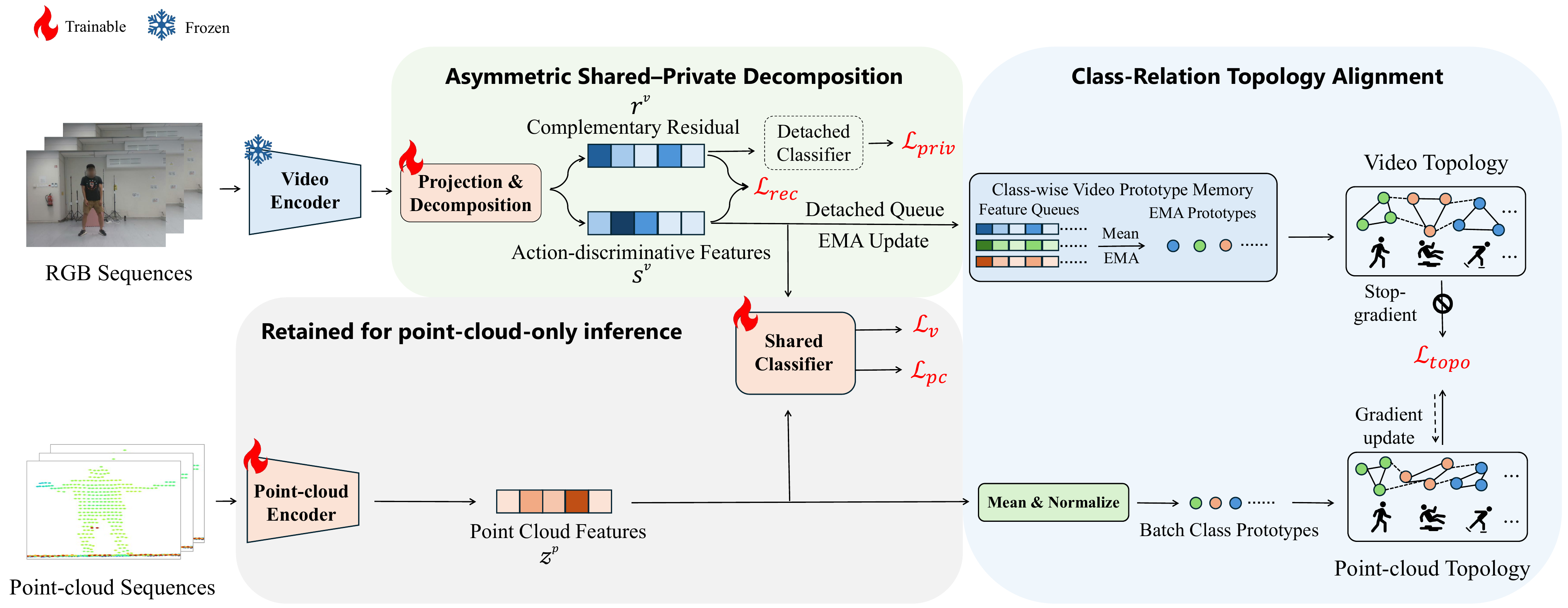}
    \caption{\textbf{Training pipeline of \method{}.} Unpaired RGB and point-cloud mini-batches share action labels but no sample correspondence. \textbf{Asymmetric shared--private decomposition} separates projected video features into an action-discriminative component and a complementary residual using classification, residual suppression, and reconstruction objectives. \textbf{The retained point-cloud recognition path} jointly supervises video and point-cloud representations through a shared classifier, while only the point-cloud encoder and classifier are used at inference. \textbf{Class-relation topology alignment} builds a stable video teacher from class-wise memory and a differentiable point-cloud student from current-batch class prototypes, then aligns their pairwise class relations while updating only the point-cloud branch.}
    \label{fig:pipeline}
\end{figure*}

\section{Related Work}

\subsection{Point-Cloud Video Recognition}

Point-cloud videos provide 3D geometric observations of human motion, but their irregular spatial structure and temporal inconsistency make action recognition difficult. Existing methods mainly improve the point-cloud backbone: P4Transformer models 4D spatio-temporal attention~\cite{p4transformer}, PSTNet and PST-Transformer apply decomposition or attention over spatio-temporal structures~\cite{pstnet,psttransformer}, PSTNet++ builds hierarchical point-tube representations~\cite{pstnetpp}, and 3DInAction studies human actions directly from 3D point clouds~\cite{threedinaction}. Recent work explores more efficient or transferable temporal modeling: PvNeXt reduces redundant temporal queries, Mamba4D uses spatial-temporal state-space models, and Point-CSA adapts pre-trained static 3D models to point-cloud videos~\cite{pvnext,mamba4d,pointcsa}. We keep the 4D backbone unchanged and instead study how unpaired RGB videos can supervise the point-cloud branch.

\subsection{Cross-Modal and Unpaired Action Transfer}

Cross-modal action representation learning has been explored for skeletons, IMUs, radar, and multimodal HAR. Prior work transfers visual, language, or multimodal knowledge through paired contrastive learning, distillation, or prompt-based semantic supervision~\cite{crossmodal_skeleton,c2vl,sugar,scople,neuron,sadvae,comodo,m2fm}. For 4D point clouds, X4D-SceneFormer transfers texture and temporal cues from synchronized RGB sequences~\cite{x4dsceneformer}. Multimodal datasets such as MMAct and RELI11D further support synchronized multi-sensor learning~\cite{mmact,reli11d}. These approaches usually require paired or carefully synchronized samples. UML shows that auxiliary unpaired modalities can improve unimodal representations~\cite{better_together}, but does not address RGB-video to sparse point-cloud-sequence transfer with point-cloud-only inference. \method{} targets this setting through class-relation supervision from label-shared RGB videos.

\subsection{Relational Alignment and Shared-Private Decomposition}

Topology-preserving and relational alignment methods show that global structure can improve cross-modal or zero-shot transfer~\cite{tpr,tomclip,structalign,spectral_graph}. Related distribution-learning methods also exploit class distributions or neighborhood structure for adaptation~\cite{gda_clip,transclip,frolic,sinpoint}. Unlike prior topology alignment in vision-language spaces or object-context graphs, we align action-class relations between a video teacher and a point-cloud student under instance-unpaired training. Shared-private decomposition is also well studied in domain and multimodal representation learning~\cite{dsn,misa,dmvae,vicreg}; in our framework, it constructs the topology teacher from the action-discriminative component while retaining excluded information in a complementary reconstruction residual.

\section{Problem Definition}

Let $\mathcal{D}_p=\{(p_i,y_i^p)\}_{i=1}^{N_p}$ contain $N_p$ point-cloud action samples, and let $\mathcal{D}_v=\{(v_j,y_j^v)\}_{j=1}^{N_v}$ contain $N_v$ video samples. Their labels belong to the same action space $\cls$, with $C=|\cls|$ classes, but no sample-wise correspondence is used during training. In the unpaired setting, there is no accessible mapping $\pi(i)$ such that $p_i$ and $v_{\pi(i)}$ are treated as the same action instance. This includes the controlled protocol used in our experiments, where synchronized multimodal datasets may contain raw correspondences, but training deliberately discards instance pairing and preserves only class labels.

The goal is to train a point-cloud classifier
\begin{equation}
    h_p(p)=g(f_p(p))
\end{equation}
that performs well at test time using point clouds only. Here $f_p$ is a point-cloud backbone and $g$ is a classifier. During training, the model uses the unpaired video dataset $\mathcal{D}_v$ as auxiliary semantic supervision.

Instance-level contrastive loss and feature regression cannot be applied because positive pairs are unavailable. Random same-class video-point-cloud pairs do not restore correspondence because the action instances may differ in execution style, viewpoint, and subject. Our method therefore constructs supervision from class-level statistics.

\section{Method}

Figure~\ref{fig:pipeline} organizes \method{} into three modules: asymmetric shared--private decomposition ($\mathcal{L}_{v}$, $\mathcal{L}_{priv}$, $\mathcal{L}_{rec}$), the point-cloud recognition path ($\mathcal{L}_{pc}$), which is the only path retained at inference, and class-relation topology alignment ($\mathcal{L}_{topo}$), which updates only the point-cloud branch.

\subsection{Point-Cloud Branch}

Given a point-cloud sequence $p_i\in\R^{T\times N\times 3}$, where $T$ is the number of frames and $N$ is the number of points per frame, the point-cloud backbone extracts a feature
\begin{equation}
    z_i^p=f_p(p_i)\in\R^d.
\end{equation}
The shared classifier $g:\R^d\rightarrow\R^C$ maps the feature to class logits:
\begin{equation}
    o_i^p=g(z_i^p)\in\R^C.
\end{equation}
The basic point-cloud classification loss is
\begin{equation}
    \mathcal{L}_{pc}=
    \frac{1}{B_p}\sum_{i=1}^{B_p}
    \mathrm{CE}(o_i^p,y_i^p).
\end{equation}
Here, $B_p$ denotes the point-cloud mini-batch size and $\mathrm{CE}(\cdot,\cdot)$ is the standard cross-entropy loss between logits and labels.

\subsection{Asymmetric Shared-Private Video Decomposition}

For each video $v_j$, we use a pretrained video encoder to extract a feature $x_j^v\in\R^{d_v}$. In our implementation, frozen InternVideo2 features~\cite{internvideo2} are used as the video semantic source. A learnable projection $W_v\in\R^{d\times d_v}$ maps video features into the point-cloud feature space:
\begin{equation}
    b_j^v=W_vx_j^v\in\R^d.
\end{equation}
The projected video feature is decomposed by $W_s,W_r\in\R^{d\times d}$ into shared and private components (bias terms are omitted for clarity):
\begin{equation}
\begin{aligned}
    s_j^v &= W_sb_j^v\in\R^d,\\
    r_j^v &= W_rb_j^v\in\R^d.
\end{aligned}
\end{equation}
Here, $s_j^v$ denotes the action-discriminative component used for cross-modal transfer, while $r_j^v$ is a complementary reconstruction residual.

The shared video component is supervised by the action label through the same classifier:
\begin{equation}
    \mathcal{L}_{v}=
    \frac{1}{B_v}\sum_{j=1}^{B_v}
    \mathrm{CE}(g(s_j^v),y_j^v).
\end{equation}
Here, $B_v$ is the video mini-batch size. This loss encourages the shared component to remain discriminative in the common action space and makes it compatible with the point-cloud classifier.

To discourage class-discriminative information in the residual component, we pass $r_j^v$ through the classifier and encourage a uniform predictive distribution. We denote by $g_{\mathrm{sg}}$ the classifier $g$ evaluated with its parameters detached and by $\bar{r}_j^v=W_r\,\mathrm{sg}(b_j^v)$ the residual computed with the stop-gradient operator $\mathrm{sg}(\cdot)$, so this constraint updates only the private branch $W_r$:
\begin{equation}
    \mathcal{L}_{priv}=
    \frac{1}{B_v}\sum_{j=1}^{B_v}
    \mathrm{KL}\left(
    \mathcal{U}(\cls)
    \;\middle\|\;
    \mathrm{softmax}(g_{\mathrm{sg}}(\bar{r}_j^v))
    \right).
\end{equation}
Here, $\mathcal{U}(\cls)\in\R^C$ is the uniform distribution over action classes.
Finally, a reconstruction constraint ensures that the decomposition preserves the original projected video feature:
\begin{equation}
    \mathcal{L}_{rec}=
    \frac{1}{B_vd}\sum_{j=1}^{B_v}
    \|s_j^v+r_j^v-\mathrm{sg}(b_j^v)\|_2^2,
\end{equation}

Together, these objectives select an action-discriminative component for teacher construction while preserving complementary information through reconstruction.

\subsection{Class-wise Video Prototype Memory and Batch Prototypes}

Because instance pairing is unavailable, \method{} aligns modalities at the class-relation level. For each class $c\in\cls$, we maintain a bounded queue $\mathcal{Q}_c^v$ of recent normalized shared video features and an EMA prototype $\mu_c^v\in\R^d$. Samples in the current video mini-batch are appended to the queue indexed by their class label. For each non-empty queue, its current prototype is
\begin{equation}
    \hat{\mu}_c^v=
    \frac{1}{|\mathcal{Q}_c^v|}
    \sum_{u\in\mathcal{Q}_c^v}u.
\end{equation}
The memory is updated by exponential moving average:
\begin{equation}
    \mu_c^v
    \leftarrow
    \rho\mu_c^v+(1-\rho)\hat{\mu}_c^v,
\end{equation}
followed by $\ell_2$ normalization, where $\rho\in[0,1)$ is the EMA momentum. The queues and EMA prototypes are initialized to zero and updated without gradient tracking. All $\ell_2$ normalizations use a small numerical stabilizer, omitted from the notation. The video teacher topology is represented by the Gram similarity matrix $A^v\in\R^{C\times C}$:
\begin{equation}
    A^v_{ab}=(\mu_a^v)^\top\mu_b^v.
\end{equation}
Let $\mathcal{C}_B=\{c\mid \exists i, y_i^p=c\}$ be the set of classes present in a point-cloud mini-batch. We retain only classes whose video prototype has been initialized:
\begin{equation}
    \mathcal{S}_B=\{c\in\mathcal{C}_B\mid \mu_c^v\neq\mathbf{0}\},
    \qquad K=|\mathcal{S}_B|.
\end{equation}
The topology objective is activated only after a readiness stage: the video memory has been populated during warm-up, and the point-cloud branch reaches a minimum training-accuracy threshold. This avoids using a cold teacher topology or an unreliable point-cloud representation. At least three valid classes are required to provide multiple pairwise relations; hence, the topology loss is omitted when $K<3$. Otherwise, for each $c\in\mathcal{S}_B$, let $\mathcal{B}_c^p=\{i\mid y_i^p=c\}$ be the point-cloud samples of class $c$ in the current mini-batch. The differentiable point-cloud prototype is
\begin{equation}
\begin{aligned}
    h_c^p
    &=
    \frac{1}{|\mathcal{B}_c^p|}
    \sum_{i\in\mathcal{B}_c^p}
    \frac{z_i^p}{\|z_i^p\|_2},\\
    \tilde{\mu}_c^p
    &=
    \frac{h_c^p}{\|h_c^p\|_2}.
\end{aligned}
\end{equation}
This design makes the topology objective a \emph{batch-induced subgraph alignment}: the video memory supplies a stable teacher subgraph, while the point-cloud side remains differentiable through current-batch class prototypes.

\subsection{Relational Topology Alignment}

\begin{table*}[t]
\centering
\setlength{\tabcolsep}{6.5pt}
\begin{small}
\begin{tabular}{lcccccc}
\toprule
& \multicolumn{3}{c}{8 Frames} & \multicolumn{3}{c}{16 Frames} \\
\cmidrule(lr){2-4}\cmidrule(lr){5-7}
Method & NTU & MM-Fi & UTD-MHAD & NTU & MM-Fi & UTD-MHAD \\
\midrule
P4Transformer~\cite{p4transformer} & 82.04 & 83.02 & 76.28 & 84.22 & 91.05 & 84.26 \\
PST-Transformer~\cite{psttransformer} & 77.21 & 89.04 & 77.67 & 84.30 & 89.66 & 80.02 \\
PSTNet~\cite{pstnet} & 75.28 & 85.74 & 76.74 & 80.25 & 87.96 & 79.07 \\
PSTNet++~\cite{pstnetpp} & 78.80 & 93.83 & 70.37 & 82.62 & 94.44 & 77.21 \\
3DInAction~\cite{threedinaction} & 71.43 & 87.00 & 54.42 & 75.04 & 92.75 & 71.30 \\
Mamba4D~\cite{mamba4d} & 74.44 & \underline{93.98} & 81.40 & 84.19 & \underline{96.61} & 84.19 \\
\midrule
UML (P4Transformer)~\cite{better_together} & \underline{82.52} & 91.98 & \underline{82.33} & \underline{85.05} & 93.06 & \underline{86.05} \\
\textbf{\method{} (P4Transformer)} & \textbf{83.53} & \textbf{94.60} & \textbf{85.58} & \textbf{86.47} & \textbf{96.76} & \textbf{87.91} \\
\bottomrule
\end{tabular}
\end{small}
\caption{Action recognition accuracy (\%$\uparrow$) against point-cloud-only and unpaired-transfer methods. UML and \method{} use P4Transformer with identical unpaired, label-shared RGB supervision, whereas the remaining methods use no RGB. Bold and underline indicate the best and second-best results in each column, respectively. All methods use point clouds only at inference time.}
\label{tab:pc}
\end{table*}

At each iteration, we use a common ordering of the $K$ classes in $\mathcal{S}_B$ for the video teacher memory and the current point-cloud batch. For $a,b\in\mathcal{S}_B$, the corresponding teacher and student topology submatrices $A^{v,B},A^{p,B}\in\R^{K\times K}$ are
\begin{equation}
\begin{aligned}
    A^{v,B}_{ab}
    &=
    (\mu_a^v)^\top\mu_b^v,\\
    A^{p,B}_{ab}
    &=
    (\tilde{\mu}_a^p)^\top\tilde{\mu}_b^p.
\end{aligned}
\end{equation}
During each update, $A^{v,B}$ is treated as a stop-gradient teacher, while gradients through $A^{p,B}$ update the point-cloud encoder. To preserve the relational structure over the sampled class subgraph, we vectorize the upper triangular off-diagonal entries of the two topology submatrices:
\begin{equation}
\begin{aligned}
    a^{v,B}
    &=
    \mathrm{vec}_{\triangle}(A^{v,B}),\\
    a^{p,B}
    &=
    \mathrm{vec}_{\triangle}(A^{p,B}),
\end{aligned}
\end{equation}
where $a^{v,B},a^{p,B}\in\R^M$ and $M=K(K-1)/2$. Let $\mathbf{1}_M\in\R^M$ be the all-ones vector. We center the two relation vectors as
\begin{equation}
\begin{aligned}
    \tilde{a}^{v,B}
    &=
    a^{v,B}
    -\frac{(\mathbf{1}_M)^\top a^{v,B}}{M}\mathbf{1}_M,\\
    \tilde{a}^{p,B}
    &=
    a^{p,B}
    -\frac{(\mathbf{1}_M)^\top a^{p,B}}{M}\mathbf{1}_M.
\end{aligned}
\end{equation}
The topology loss is one minus their Pearson correlation:
\begin{equation}
    \mathcal{L}_{topo}
    =
    1-
    \frac{
        (\tilde{a}^{v,B})^\top \tilde{a}^{p,B}
    }{
        \|\tilde{a}^{v,B}\|_2
        \|\tilde{a}^{p,B}\|_2+\epsilon
    }.
\end{equation}
Here, $\epsilon>0$ is a numerical stabilizer for relation vectors with small variance. In the non-degenerate case and ignoring $\epsilon$, centering removes a global additive offset, while normalization makes the correlation invariant to positive global rescaling of either relation vector. The loss therefore compares the global linear pattern of pairwise class similarities rather than their absolute cross-modal values; this invariance does not extend to arbitrary nonlinear transformations of the similarities.

We apply topology alignment only after two readiness conditions are met. The point-cloud classifier must first learn a minimally reliable feature space, and the video memory must accumulate stable class prototypes. In our implementation, topology regularization is enabled only when the EMA of training point-cloud accuracy exceeds a threshold. Since each mini-batch contains only a subset of the full label space, the objective performs stochastic subgraph matching rather than requiring the full class graph at every iteration. For $K=|\mathcal{S}_B|$, the objective compares the $K(K-1)/2$ pairwise relations in the current class subset. Across iterations, different sampled class subsets provide complementary partial views of the teacher topology. The topology weight is ramped up gradually:
\begin{equation}
    \gamma_t=\gamma_{\max}\cdot
    \min\left(1,\max\left(0,\frac{t-t_0}{T_{\mathrm{ramp}}}\right)\right).
\end{equation}
Here, $t$ is the current iteration, $t_0$ is the topology activation iteration, $T_{\mathrm{ramp}}$ is the ramp duration, and $\gamma_{\max}$ is the maximum topology weight. This schedule prevents early noisy point-cloud prototypes from destabilizing training.

\subsection{Training Objective}

The final training objective is
\begin{align}
    \mathcal{L}
    =&\ \mathcal{L}_{pc}
    +\alpha\mathcal{L}_{v}
    +\gamma_t\mathcal{L}_{topo} 
    +\mathcal{L}_{priv}
    +\mathcal{L}_{rec}.
\end{align}
Here, $\alpha$ controls the video classification objective and $\gamma_t$ is defined by the readiness-aware ramp above.
At inference time, all video components are discarded, and only the point-cloud branch $g(f_p(p))$ is used.

\begin{table*}[t]
\centering
\setlength{\tabcolsep}{6pt}
\begin{small}
\begin{tabular}{lcccccc}
\toprule
& \multicolumn{3}{c}{8 Frames} & \multicolumn{3}{c}{16 Frames} \\
\cmidrule(lr){2-4}\cmidrule(lr){5-7}
Method & NTU & MM-Fi & UTD-MHAD & NTU & MM-Fi & UTD-MHAD \\
\midrule
KD~\cite{kd} & 86.20 & \underline{95.30} & 83.40 & 88.20 & 96.45 & 88.37 \\
DKD~\cite{dkd} & 84.66 & 94.44 & \underline{87.81} & 87.04 & 95.06 & \underline{89.77} \\
RKD~\cite{rkd} & \underline{86.47} & 93.98 & 86.51 & \underline{89.43} & 96.60 & 88.84 \\
X4D-SceneFormer~\cite{x4dsceneformer} & \textbf{87.29} & \textbf{96.91} & \textbf{88.37} & \textbf{89.79} & \textbf{97.53} & \textbf{90.23} \\
\midrule
\method{} & 83.53 & 94.60 & 85.58 & 86.47 & \underline{96.76} & 87.91 \\
\midrule
\textit{\method{} / paired ref.\ max (\%)} & \textit{95.69} & \textit{97.62} & \textit{96.84} & \textit{96.30} & \textit{99.21} & \textit{97.43} \\
\bottomrule
\end{tabular}
\end{small}
\caption{Action recognition accuracy (\%$\uparrow$) compared with four paired-transfer references. KD, DKD, RKD, and X4D-SceneFormer use synchronized RGB--point-cloud pairs, whereas \method{} uses unpaired, label-shared RGB data. The last row reports the accuracy of \method{} as a percentage of the maximum among the four listed paired references in each column. Bold and underline indicate the highest and second-highest displayed accuracies, respectively. All methods use point clouds only at inference time. The paired references represent an idealized upper bound that requires calibrated and synchronized multimodal sensors; retaining 95.69--99.21\% of this bound without any pairing makes \method{} a practical alternative when paired data are unavailable.}
\label{tab:paired}
\end{table*}

\section{Experiments}

\subsection{Datasets}

We evaluate on three multimodal action datasets, using point clouds as the target modality and RGB videos only as training-time auxiliary data. Although the raw modalities are synchronized, training discards sample-wise correspondence by independently shuffling the point-cloud and video-feature streams.

\textbf{NTU RGB+D}~\cite{ntu_rgbd} contains 56,880 RGB-D samples from 40 subjects and 60 action classes. We follow the official cross-subject split. Masked depth frames are back-projected into point-cloud sequences using Kinect intrinsics. During training, each sequence is sampled to the target number of frames and 1024 points per frame, then centered and scaled to a unit sphere.

\textbf{MM-Fi}~\cite{mmfi} contains 1,080 multimodal sequences from 40 subjects and 27 action categories, with synchronized RGB, depth, LiDAR, mmWave radar, and WiFi streams. We follow the official cross-subject split and use LiDAR as the point-cloud modality. Raw LiDAR frames are decoded into 3D points with extreme outliers removed. Each long sequence is divided into three temporal segments, from which we sample the target number of frames and retain 1024 points per point-cloud frame.

\textbf{UTD-MHAD}~\cite{utd_mhad} contains 861 valid sequences from 8 subjects and 27 action classes. We train on subjects S1, S3, S4, S5, S7, and S8, and test on subjects S2 and S6. Depth sequences are back-projected into point-cloud sequences using UTD camera intrinsics. Point-cloud clips are sampled to the target number of frames and 1024 points per frame, then normalized.

\subsection{Implementation Details}

Unless otherwise specified, the point-cloud branch uses P4Transformer. Each point-cloud sequence is sampled to either 8 or 16 frames with 1024 points per frame. RGB videos are encoded offline with a frozen InternVideo2 encoder~\cite{internvideo2}. All P4Transformer variants share the same backbone, data, augmentation, and training schedule, and differ only in the classifier. P4Transformer in Table~\ref{tab:pc} keeps its original MLP head, whereas PC-only, UML, and \method{} use our linear shared classifier, which is randomly initialized for PC-only and initialized with normalized video class means from the projection and shared head for UML and \method{}. During training, we optimize the point-cloud branch, video projection, shared-private video heads, and classifier for 50 epochs using AdamW with an initial learning rate of $5\times10^{-4}$, cosine learning-rate scheduling, batch size 8, and weight decay 0.05. Point-cloud augmentation includes random rotation about the vertical axis, random scaling, and Gaussian jitter.

The video teacher memory stores up to 128 recent features per class and is updated from the start of training with $\rho=0.9$. Topology regularization is enabled after one warm-up epoch and after the exponential-moving-average training accuracy of the point-cloud branch reaches 0.70. We ramp the topology weight over two epochs to $\gamma_{\max}=0.5$ and set $\alpha=0.5$ for all datasets.

\subsection{Main Results}

\textbf{Comparison with point-cloud-only and unpaired-transfer methods.} Table~\ref{tab:pc} compares \method{} with representative point-cloud action-recognition architectures~\cite{p4transformer,psttransformer,pstnet,pstnetpp,threedinaction,mamba4d} and UML~\cite{better_together} using both 8- and 16-frame inputs. The point-cloud baselines use no RGB, whereas UML and \method{} share the same P4Transformer backbone and unpaired, label-shared RGB supervision. \method{} ranks first in all six settings and consistently improves over UML under the controlled backbone and supervision.

\textbf{Comparison with paired RGB supervision.} Table~\ref{tab:paired} provides reference comparisons with KD, DKD, RKD, and X4D-SceneFormer~\cite{kd,dkd,rkd,x4dsceneformer}, which use synchronized RGB--point-cloud pairs as stronger instance-level supervision. Despite using only unpaired RGB data, \method{} retains 95.69--99.21\% of the best paired accuracy across the six settings, coming closest on 16-frame MM-Fi.

\begin{figure*}[t]
    \centering
    \includegraphics[width=\linewidth]{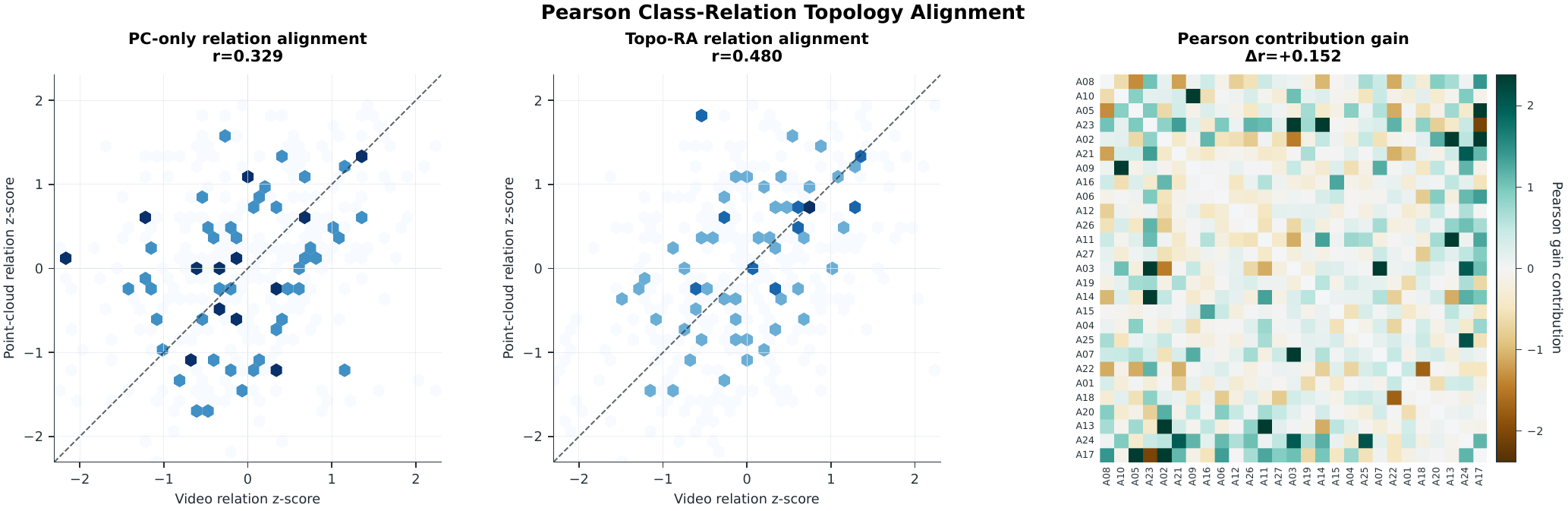}
    \caption{\textbf{Class-relation topology alignment on MM-Fi.} Hexagonal bins compare $z$-scored video and point-cloud class-pair relations, with the dashed line denoting perfect agreement. Relative to the PC-only baseline, \method{} increases Pearson correlation from 0.329 to 0.480; the right panel shows the contribution of each class pair to this improvement.}
    \label{fig:topology_analysis}
\end{figure*}

\subsection{Ablation Study}

Table~\ref{tab:ablation} evaluates each proposed component under the same label-shared transfer setup on MM-Fi. The shared classifier first improves the point-cloud baseline through label-level supervision. Topology alignment provides the larger standalone gain by adding inter-class structure beyond independent class targets, while the shared-private decomposition improves the quality of video prototypes. Their combination performs best, suggesting that cleaner prototypes and relational alignment play complementary roles. The two components operate at different stages: decomposition determines the action-discriminative evidence used to construct the video topology, whereas alignment determines how that topology supervises the point-cloud representation. The gain of the complete model over either component alone shows that these roles are not redundant.

\begin{table}[t]
\centering
\setlength{\tabcolsep}{4pt}
\begin{small}
\begin{tabular}{lcccc}
\toprule
Method & RGB & Topo. & S/P & MM-Fi \\
\midrule
PC Baseline &  &  &  & 90.28 \\
Label-Shared Transfer & \cmark &  &  & 93.06 \\
Shared-Private Teacher & \cmark &  & \cmark & 93.83 \\
Topology-Guided Transfer & \cmark & \cmark &  & 95.37 \\
\method{} & \cmark & \cmark & \cmark & 96.76 \\
\bottomrule
\end{tabular}
\end{small}
\caption{Action recognition accuracy (\%$\uparrow$) for the component analysis on MM-Fi under the 16-frame setting. Label-Shared Transfer uses unpaired RGB supervision only through the shared classifier. Shared-Private Teacher and Topology-Guided Transfer evaluate the two proposed components separately, while \method{} combines them. Topo. and S/P denote topology alignment and shared-private teacher construction, respectively.}
\label{tab:ablation}
\end{table}

\subsection{Class-Relation Topology Analysis}

Figure~\ref{fig:topology_analysis} shows that \method{} produces tighter agreement with the video teacher than the PC-only baseline. Because the relation vectors are standardized and Pearson correlation is invariant to global shift and scale, the increase reflects better agreement in relative class organization rather than a uniform change in similarity magnitude. The contribution map further shows gains across many class pairs instead of one class or an isolated block, yielding more consistent aggregate class geometry across modalities. This distributed change agrees with the stochastic subgraph design: each mini-batch aligns only its batch-present classes, while different class subsets collectively convey the broader teacher structure over training. Unlike direct feature regression, the objective preserves this relational pattern without requiring video and point-cloud prototypes to share identical absolute values. Together with the ablation results, this supports the intended mechanism of transferring global relational structure while retaining modality-specific point-cloud representations.

\subsection{Modality-Disjoint Cross-Subject Transfer}

Table~\ref{tab:mmfi_xsub} evaluates a modality-disjoint variant of the MM-Fi cross-subject protocol, in which the training subjects are partitioned into non-overlapping video-only and point-cloud-only subsets while the test subjects remain held out. All methods use the same split and point-cloud-only inference. As in Table~\ref{tab:pc}, the two P4Transformer baselines differ only in the classifier (see Implementation Details). \method{} reaches 92.75\%, outperforming the listed references, including Mamba4D~\cite{mamba4d}, and improving this classifier-matched PC-only baseline by 4.32 points. Since class relations are defined over actions rather than subjects, this split changes the samples behind each video prototype but not the relational structure that the teacher conveys. \method{} therefore remains effective when the modalities share neither training instances nor training subjects.

\begin{table}[t]
\centering
\setlength{\tabcolsep}{3pt}
\begin{small}
\begin{tabular}{lc}
\toprule
Method & MM-Fi X-Sub \\
\midrule
P4Transformer & 90.12 \\
PST-Transformer & 86.57 \\
PSTNet & 81.79 \\
PSTNet++ & 75.62 \\
3DInAction & 84.72 \\
Mamba4D & 87.35 \\
\midrule
PC only (P4Transformer) & 88.43 \\
\method{} (P4Transformer) & \textbf{92.75} \\
\bottomrule
\end{tabular}
\end{small}
\caption{Action recognition accuracy (\%$\uparrow$) under the 16-frame modality-disjoint MM-Fi cross-subject protocol. P4Transformer uses its original classifier, whereas PC only (P4Transformer) uses the classifier adopted in our method.}
\label{tab:mmfi_xsub}
\end{table}

\section{Conclusion}

We introduce \method{} for unpaired video-to-point-cloud action recognition. It transfers label-shared RGB supervision by matching point-cloud class subgraphs to a stable video topology, with shared-private decomposition constructing an action-discriminative teacher. Results across three datasets, including a modality-disjoint cross-subject protocol, support class-relation topology as an effective bridge for unpaired transfer. Future work will extend this framework to videos and point clouds from different sources with only partially overlapping action classes, and to unpaired transfer under severe domain shift.

% \clearpage
\section{Acknowledgments}
Yanbin Liu is supported by an Australian Research Council (ARC) Discovery Early Career Researcher Award (DECRA), project number DE260100509.

\bibliography{references}

@inproceedings{internvideo2,
  title={InternVideo2: Scaling Foundation Models for Multimodal Video Understanding},
  author={Wang, Yi and Li, Kunchang and Li, Xinhao and Yu, Jiashuo and He, Yinan and Chen, Guo and Pei, Baoqi and Zheng, Rongkun and Wang, Zun and Shi, Yansong and Jiang, Tianxiang and Li, Songze and Xu, Jilan and Zhang, Hongjie and Huang, Yifei and Qiao, Yu and Wang, Yali and Wang, Limin},
  booktitle={European Conference on Computer Vision (ECCV)},
  pages={396--416},
  year={2024}
}

@article{kd,
  title={Distilling the Knowledge in a Neural Network},
  author={Hinton, Geoffrey and Vinyals, Oriol and Dean, Jeff},
  journal={arXiv preprint arXiv:1503.02531},
  year={2015}
}

@inproceedings{dkd,
  title={Decoupled Knowledge Distillation},
  author={Zhao, Borui and Cui, Quan and Song, Renjie and Qiu, Yiyu and Liang, Jiajun},
  booktitle={Proceedings of the IEEE/CVF Conference on Computer Vision and Pattern Recognition (CVPR)},
  pages={11953--11962},
  year={2022}
}

@inproceedings{rkd,
  title={Relational Knowledge Distillation},
  author={Park, Wonpyo and Kim, Dongju and Lu, Yan and Cho, Minsu},
  booktitle={Proceedings of the IEEE/CVF Conference on Computer Vision and Pattern Recognition (CVPR)},
  pages={3967--3976},
  year={2019}
}

@inproceedings{p4transformer,
  title={Point 4D Transformer Networks for Spatio-Temporal Modeling in Point Cloud Videos},
  author={Fan, Hehe and Yang, Yi and Kankanhalli, Mohan},
  booktitle={CVPR},
  year={2021}
}

@article{psttransformer,
  title={Point Spatio-Temporal Transformer Networks for Point Cloud Video Modeling},
  author={Fan, Hehe and Yang, Yi and Kankanhalli, Mohan},
  journal={IEEE Transactions on Pattern Analysis and Machine Intelligence},
  year={2023}
}

@inproceedings{pstnet,
  title={PSTNet: Point Spatio-Temporal Convolution on Point Cloud Sequences},
  author={Fan, Hehe and Yu, Xin and Ding, Yuhang and Yang, Yi and Kankanhalli, Mohan},
  booktitle={ICLR},
  year={2021}
}

@article{pstnetpp,
  title={Deep Hierarchical Representation of Point Cloud Videos via Spatio-Temporal Decomposition},
  author={Fan, Hehe and Yu, Xin and Yang, Yi and Kankanhalli, Mohan},
  journal={IEEE Transactions on Pattern Analysis and Machine Intelligence},
  year={2022}
}

@inproceedings{threedinaction,
  title={3DInAction: Understanding Human Actions in 3D Point Clouds},
  author={Ben-Shabat, Yizhak and others},
  booktitle={CVPR},
  year={2024}
}

@inproceedings{pvnext,
  title={PvNeXt: Rethinking Network Design and Temporal Motion for Point Cloud Video Recognition},
  author={Wang, Jie and Xu, Tingfa and Ding, Lihe and Zhang, Xinjie and Bai, Long and Li, Jianan},
  booktitle={ICLR},
  year={2025}
}

@inproceedings{mamba4d,
  title={Mamba4D: Efficient 4D Point Cloud Video Understanding with Disentangled Spatial-Temporal State Space Models},
  author={Liu, Jiuming and Han, Jinru and Liu, Lihao and Aviles-Rivero, Angelica I. and Jiang, Chaokang and Liu, Zhe and Wang, Hesheng},
  booktitle={CVPR},
  pages={17626--17636},
  year={2025}
}

@inproceedings{pointcsa,
  title={Adapting Pre-trained 3D Models for Point Cloud Video Understanding via Cross-frame Spatio-temporal Perception},
  author={Lv, Baixuan and Zha, Yaohua and Dai, Tao and Yuerong, Xue and Chen, Ke and Xia, Shu-Tao},
  booktitle={CVPR},
  pages={12413--12422},
  year={2025}
}

@inproceedings{x4dsceneformer,
  title={X4D-SceneFormer: Enhanced Scene Understanding on 4D Point Cloud Videos through Cross-Modal Knowledge Transfer},
  author={Jing, Linglin and Xue, Ying and Yan, Xu and Zheng, Chaoda and Wang, Dong and Zhang, Ruimao and Wang, Zhigang and Fang, Hui and Zhao, Bin and Li, Zhen},
  booktitle={AAAI},
  volume={38},
  pages={2670--2678},
  year={2024}
}

@article{crossmodal_skeleton,
  title={Cross-Modal Contrastive Pre-Training for Few-Shot Skeleton Action Recognition},
  author={Lu, Mingqi and Yang, Siyuan and Lu, Xiaobo and Liu, Jun},
  journal={IEEE Transactions on Circuits and Systems for Video Technology},
  year={2024}
}

@article{c2vl,
  title={Vision-Language Meets the Skeleton: Progressively Distillation With Cross-Modal Knowledge for 3D Action Representation Learning},
  author={Chen, Yang and He, Tian and Fu, Junfeng and Wang, Ling and Guo, Jingcai and Hu, Ting and Cheng, Hong},
  journal={IEEE Transactions on Multimedia},
  year={2025}
}

@inproceedings{sugar,
  title={SUGAR: Learning Skeleton Representation with Visual-Motion Knowledge for Action Recognition},
  author={Ye, Qilang and Zhou, Yu and He, Lian and Zhang, Jie and others},
  booktitle={arXiv preprint},
  year={2025}
}

@inproceedings{comodo,
  title={COMODO: Cross-Modal Video-to-IMU Distillation for Efficient Egocentric Human Activity Recognition},
  author={Chen, Baiyu and Wongso, Wilson and Li, Zechen and Khaokaew, Yonchanok and Xue, Hao and Salim, Flora},
  booktitle={arXiv preprint},
  year={2025}
}

@inproceedings{mmact,
  title={MMAct: A Large-Scale Dataset for Cross Modal Human Action Understanding},
  author={Kong, Quan and others},
  booktitle={ICCV},
  year={2019}
}

@inproceedings{reli11d,
  title={RELI11D: A Comprehensive Multimodal Human Motion Dataset and Method},
  author={Yan, Ming and Zhang, Yan and Cai, Shuqiang and others},
  booktitle={CVPR},
  year={2024}
}

@inproceedings{actionmae,
  title={Towards Good Practices for Missing Modality Robust Action Recognition},
  author={Woo, Sangmin and Lee, Sumin and Park, Yeonju and Nugroho, Muhammad Adi and Kim, Changick},
  booktitle={Proceedings of the AAAI Conference on Artificial Intelligence},
  volume={37},
  number={3},
  pages={2776--2784},
  year={2023}
}

@inproceedings{ntu_rgbd,
  title={NTU RGB+D: A Large Scale Dataset for 3D Human Activity Analysis},
  author={Shahroudy, Amir and Liu, Jun and Ng, Tian-Tsong and Wang, Gang},
  booktitle={CVPR},
  year={2016}
}

@inproceedings{mmfi,
  title={MM-Fi: Multi-Modal Non-Intrusive 4D Human Dataset for Versatile Wireless Sensing},
  author={Yang, Jianfei and Huang, He and Zhou, Yunjiao and Chen, Xinyan and Xu, Yuecong and Yuan, Shenghai and Zou, Han and Lu, Chris Xiaoxuan and Xie, Lihua},
  booktitle={NeurIPS Datasets and Benchmarks},
  year={2023}
}

@inproceedings{utd_mhad,
  title={UTD-MHAD: A Multimodal Dataset for Human Action Recognition Utilizing a Depth Camera and a Wearable Inertial Sensor},
  author={Chen, Chen and Jafari, Roozbeh and Kehtarnavaz, Nasser},
  booktitle={IEEE International Conference on Image Processing},
  pages={168--172},
  year={2015}
}

@inproceedings{better_together,
  title={Better Together: Leveraging Unpaired Multimodal Data for Stronger Unimodal Models},
  author={Gupta, Sharut and Sundaram, Shobhita and Wang, Chenyu and Jegelka, Stefanie and Isola, Phillip},
  booktitle={ICLR},
  year={2026}
}

@inproceedings{tpr,
  title={TPR: Topology-Preserving Reservoirs for Generalized Zero-Shot Learning},
  author={Chen, Hui and Liu, Yanbin and Ma, Yongqiang and Zheng, Nanning and Yu, Xin},
  booktitle={NeurIPS},
  year={2024}
}

@inproceedings{tomclip,
  title={Topological Alignment of Shared Vision-Language Embedding Space},
  author={You, Junwon and Kang, Dasol and Jung, Jae-Hun},
  booktitle={arXiv preprint},
  year={2025}
}

@inproceedings{structalign,
  title={StructAlign: Structured Cross-Modal Alignment for Continual Text-to-Video Retrieval},
  author={Wang, Shaokun and Guan, Weili and Han, Jizhou and Wu, Jianlong and Hu, Yupeng and Nie, Liqiang},
  booktitle={arXiv preprint},
  year={2025}
}

@inproceedings{spectral_graph,
  title={Distilling Spectral Graph for Object-Context Aware Open-Vocabulary Semantic Segmentation},
  author={Kim, Chanyoung and Ju, Dayun and Han, Woojung and Yang, Ming-Hsuan and Hwang, Seong Jae},
  booktitle={CVPR},
  year={2025}
}

@inproceedings{dsn,
  title={Domain Separation Networks},
  author={Bousmalis, Konstantinos and Trigeorgis, George and Silberman, Nathan and Krishnan, Dilip and Erhan, Dumitru},
  booktitle={NeurIPS},
  year={2016}
}

@inproceedings{misa,
  title={MISA: Modality-Invariant and -Specific Representations for Multimodal Sentiment Analysis},
  author={Hazarika, Devamanyu and Zimmermann, Roger and Poria, Soujanya},
  booktitle={ACM Multimedia},
  year={2020}
}

@inproceedings{dmvae,
  title={Private-Shared Disentangled Multimodal VAE for Learning of Hybrid Latent Representations},
  author={Lee, Mihee and Pavlovic, Vladimir},
  booktitle={arXiv preprint},
  year={2021}
}

@inproceedings{vicreg,
  title={VICReg: Variance-Invariance-Covariance Regularization for Self-Supervised Learning},
  author={Bardes, Adrien and Ponce, Jean and LeCun, Yann},
  booktitle={ICLR},
  year={2022}
}

@inproceedings{scople,
  title={Semantic-Guided Cross-Modal Prompt Learning for Skeleton-Based Zero-Shot Action Recognition},
  author={Zhu, Anqi and Zhu, Jingmin and Bailey, James and Gong, Mingming and Ke, Qiuhong},
  booktitle={CVPR},
  year={2025}
}

@inproceedings{neuron,
  title={Neuron: Learning Context-Aware Evolving Representations for Zero-Shot Skeleton Action Recognition},
  author={Chen, Yang and Guo, Jingcai and Guo, Song and Tao, Dacheng},
  booktitle={CVPR},
  year={2025}
}

@inproceedings{sadvae,
  title={SA-DVAE: Improving Zero-Shot Skeleton-Based Action Recognition by Disentangled Variational Autoencoders},
  author={Li, Sheng-Wei and Wei, Zi-Xiang and Chen, Wei-Jie and Yu, Yi-Hsin and Yang, Chih-Yuan and Hsu, Jane Yung-jen},
  booktitle={International Conference on Multimedia Modeling},
  year={2024}
}

@article{m2fm,
  title={M2FM: A Multimodal Fusion Model for Human Action Recognition With Camera and Millimeter-Wave Radar},
  author={Yi, Jiangang and Zou, Hongfeng and Ling, Mingcheng and Gao, Jun and Murphey, Yi Lu},
  journal={IEEE Internet of Things Journal},
  volume={12},
  number={21},
  pages={45610--45623},
  doi={10.1109/JIOT.2025.3600817},
  year={2025}
}

@inproceedings{gda_clip,
  title={A Hard-to-Beat Baseline for Training-Free CLIP-Based Adaptation},
  author={Wang, Zhengbo and Liang, Jian and Sheng, Lijun and He, Ran and Wang, Zilei and Tan, Tieniu},
  booktitle={ICLR},
  year={2024}
}

@inproceedings{transclip,
  title={Boosting Vision-Language Models with Transduction},
  author={Zanella, Maxime and Gerin, Benoit and Ben Ayed, Ismail},
  booktitle={NeurIPS},
  year={2024}
}

@inproceedings{frolic,
  title={Enhancing Zero-Shot Vision Models by Label-Free Prompt Distribution Learning and Bias Correcting},
  author={Zhu, Xingyu and Zhu, Beier and Tan, Yi and Wang, Shuo and Hao, Yanbin and Zhang, Hanwang},
  booktitle={NeurIPS},
  year={2024}
}

@inproceedings{sinpoint,
  title={Rethinking Point Cloud Data Augmentation: Topologically Consistent Deformation},
  author={Bi, Jian and Wu, Qianliang and Li, Xiang and Chen, Shuo and Qian, Jianjun and Luo, Lei and Yang, Jian},
  booktitle={ICML},
  year={2025}
}

\end{document}